\documentclass[conference]{IEEEtran}
\IEEEoverridecommandlockouts
\usepackage{cite}

\usepackage{amsmath,amssymb,amsfonts}
\usepackage{graphicx}
\usepackage{textcomp}
\usepackage{xcolor}
\usepackage{hyperref}

\usepackage{subcaption}

\def\BibTeX{{\rm B\kern-.05em{\sc i\kern-.025em b}\kern-.08em
    T\kern-.1667em\lower.7ex\hbox{E}\kern-.125emX}}
    
\begin{document}

\title{Teaching Artificial Intelligence through Physical Robot Path Planning without Prior ROS Knowledge}

\author{\IEEEauthorblockN{Fabrício Jailson Barth}
\IEEEauthorblockA{\textsc{Insper}\\
São Paulo, Brazil \\
fabriciojb@insper.edu.br}
\and
\IEEEauthorblockN{Diego Pavan Soler}
\IEEEauthorblockA{\textsc{Insper}\\
São Paulo, Brazil \\
DiegoPS@insper.edu.br}
\and
\IEEEauthorblockN{Rafael Corsi Ferrão}
\IEEEauthorblockA{\textsc{Insper}\\
São Paulo, Brazil \\
rafael.corsi@insper.edu.br}
}

\maketitle
\let\thefootnote\relax\footnote{\\979-8-3195-6846-5/26/\$31.00\textcopyright2026 IEEE}


\begin{abstract}
Teaching search algorithms through physical robots can help students connect AI concepts to real-world applications, but introducing robotics middleware such as ROS 2 often shifts the learning focus from AI to software integration. This paper presents and evaluates a path-planning activity for undergraduate Artificial Intelligence courses that enables students to experience realistic robotic navigation while avoiding the complexity of robotics middleware. Students implement an $A^{*}$ based path planner through a single Python interface integrated with an instructor-maintained ROS 2 infrastructure, allowing them to address authentic path-planning challenges, including partial observability, obstacle clearance, replanning, and trajectory smoothing, without interacting directly with ROS 2. 
We describe the design of the activity and report student perceptions of learning, workload, and the educational value of abstracting the robotics infrastructure, based on a questionnaire completed by 26 of 40 students (65\%) in a single course offering at one institution. Respondents generally perceived the approach as allowing them to focus on AI concepts while still engaging with important constraints of physical robotic systems. 
\end{abstract}

\begin{IEEEkeywords}
Robotics, AI, Search Algorithms
\end{IEEEkeywords}

\section{Introduction}

Search and planning algorithms, a core component of introductory AI curricula \cite{russell2020artificial}, are typically taught in discrete, fully observable, and deterministic simulated environments. These settings allow students to focus on algorithmic reasoning without 
dealing with the complexity of physical systems. However, they also make it easy for students to remain unaware of how those algorithms behave when facing real-world constraints.

Robotic platforms offer a natural bridge between theory and practice. A robot navigating a physical maze must plan a path, account for obstacles, reason under partial observability, and produce smooth trajectories that physical actuators can execute. These properties distinguish a meaningful engineering challenge from a textbook exercise. At the same time, integrating a physical robot into an undergraduate AI course is non-trivial. Robotic middleware such as ROS 2 \cite{macenski2022robot} introduces a steep learning curve that is unrelated to the course objectives. When students must learn message-passing architectures, sensor drivers, and coordinate transformations in addition to the AI algorithms, they risk spending most of their effort on infrastructure rather than on reasoning.

Several approaches can mitigate this tension. Simulation frameworks such as Gazebo \cite{koenigDesignUseParadigms2004} and Webots\footnote{\href{http://www.cyberbotics.com}{http://www.cyberbotics.com}} provide realistic robotic environments without requiring physical hardware, but they cannot fully reproduce the variability and failure modes of physical deployment. Full robotics courses typically devote substantial time to the robotic software stack before introducing AI techniques; this model is appropriate when robotics is the primary learning objective, but it is difficult to accommodate in a general AI course. A third approach, which we adopt, is to provide a pre-built robotic infrastructure while exposing students only to a narrow, well-defined interface for the AI component.

This paper presents a path-planning activity designed around this third approach. Students in an undergraduate AI course implement an $A^{*}$ based path planner as a single Python class, which is integrated with an instructor-maintained ROS 2 system running on a physical robot. $A^{*}$ is a pathfinding algorithm that finds the lowest-cost route by combining the cost already traveled with an estimate of the remaining distance to the goal. Students do not interact with ROS 2 directly. 

The activity retains partial observability, obstacle clearance, replanning, and trajectory smoothing without requiring students to interact with ROS 2. The activity was first deployed in 2023 and has been offered in subsequent semesters. We describe the design and report questionnaire-based student perceptions of learning, workload, and the educational value of this abstraction from the 2026.1 offering.

\section{Background}
\label{sec:background}

Educational robotics can make abstract computing concepts tangible, and prior reviews report benefits for learning, motivation, creativity, and engagement, though outcomes depend on instructional design \cite{benittiExploringEducationalPotential2012c,anwarSystematicReviewStudies2019}. In higher education, mobile robots and project-based robotics activities have been associated with positive perceptions, motivation, and learning outcomes, but can also introduce stress when the technical scope is too open-ended \cite{santosImpactEducationalRobots2023,jormanainenIntensiveRoboticsCourse2024}. This motivates robotics activities that preserve authentic constraints while keeping the learning target focused.

Physical robotics and autonomous-systems curricula expose students to uncertainty, debugging, sensing, planning, control, and risk \cite{ikedaGuidingDevelopmentUndergraduate2023,agnihotriTeachingAutonomousSystems2020}. ROS-based courses and platforms show the value of modern robotics infrastructure for navigation, modeling, embedded systems, and project-based development \cite{pintoROS2BasedRoboticsCourse2025,lima2023upgrading,juniorAttabot20OpenSource2023}, but they often make robotics middleware a major learning objective. For a general AI course, this overhead can distract from search and planning. Simulation can reduce that overhead: Gazebo supports high-fidelity robotic experimentation \cite{koenigDesignUseParadigms2004}, and both simulated and physical projects can support motivation, with physical robots perceived as somewhat more engaging \cite{jormanainenSimulationVsReality2025}.

\section{Educational Context}
\label{sec:context}

The activity was conducted in the course \textit{Artificial Intelligence and Robotics},  a required third-semester course for undergraduate Computer Science students at Insper, a private higher-education institution in São Paulo, Brazil. The course is a required component of the Computer Science curriculum and is typically taken in the third semester.
Students enrolling in the course have prior knowledge of Python programming and basic data structures~\cite{10.1145/3626252.3630841}, as 
all activities and projects are implemented in Python. No prior knowledge of robotics or ROS is assumed.


The course is structured around the textbook \textit{Artificial Intelligence: A Modern Approach} by 
Russell and Norvig \cite{russell2020artificial}, which serves as the primary reference for 
both the theoretical concepts and the sequencing of topics. Over a 13-week semester, students 
study: (1) introduction to artificial intelligence and autonomous agents; (2) state-space 
search, including uninformed search algorithms such as breadth-first search, depth-first search, and uniform-cost search; (3) heuristic search, including greedy best-first search and
$A^{*}$; (4) constraint satisfaction problems; (5) adversarial search in competitive environments 
through the minimax algorithm, and (6) reinforcement learning, with emphasis on Q-learning 
and SARSA, supported by hands-on exercises using the OpenAI Gym framework \cite{gymnasium}.

The robotics activity takes place at the end of the semester, in the final instructional block. Before starting the activity, students have completed all six content blocks listed above and have submitted an intermediate project involving $A^{*}$ applied to a combinatorial planning problem, a path planning problem in a grid environment, or any other related problem. They have also attended a single introductory lecture covering basic robotics concepts. Beyond that lecture, students have no prior exposure to robot localization, mapping, or low-level motor control. Students have no prior exposure to ROS or any specific robotics middleware.

\begin{figure*}[htbp]
\centering
\includegraphics[width=1\textwidth]{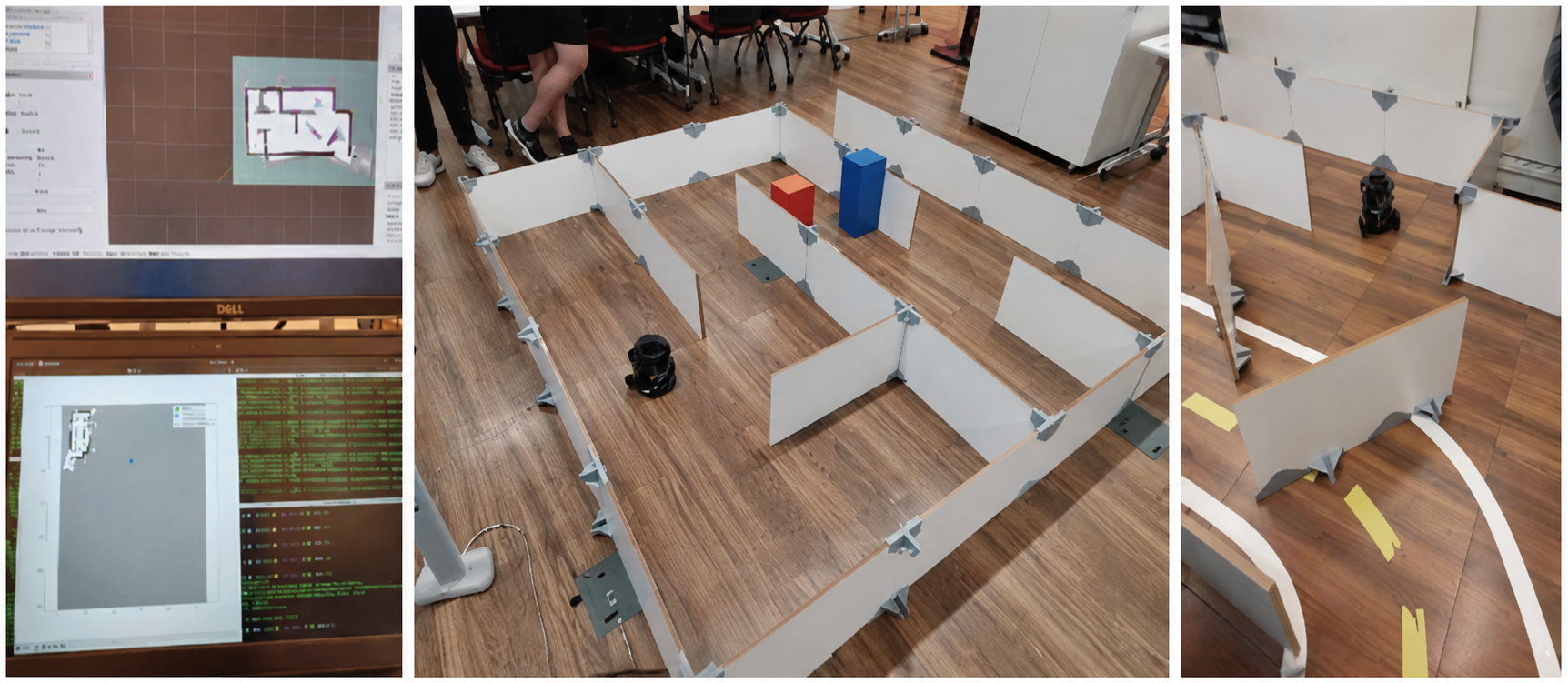}
\caption{Physical maze environment for the path planning activity.}
\label{fig:maze}
\end{figure*}

The path planning activity is the final project of the course. Teams of three students are given three class sessions to 
implement and test their solution in a physical maze environment as illustrated at Figure \ref{fig:maze}. 
Consequently, the activity challenges students to apply search algorithms learned earlier in the course to a realistic robotic path-planning problem.

\subsection{Activity Design}
\label{sec:activity}

The educational objective of the activity is to enable students to apply the search algorithms studied earlier in the course to a realistic robotic path-planning problem while avoiding the additional cognitive load associated with robotics middleware. Rather than learning ROS, students are expected to reason about how classical search algorithms must be adapted to deal with incomplete maps, obstacle clearance, replanning, and trajectory simplification.

The central design decision was to abstract away the robotic infrastructure so that students could focus exclusively on the AI problem. ROS, sensor drivers, localization, and motor control are handled by an instructor-maintained system running on a TurtleBot3 Burger with ROS 2 Humble, using Cartographer/Nav2 for mapping and navigation and data from odometry and laser scans. Students interact with this system through a single, well-defined interface: a Python class\footnote{\href{https://github.com/Insper/ia\_robotica}{https://github.com/Insper/ia\_robotica}\label{repo}} that receives a map and start/goal coordinates and returns a planned path.

This abstraction keeps the cognitive load bounded and avoids situations where students spend most of the available time 
debugging middleware rather than reasoning about search algorithms. At the same time, the activity preserves several 
properties of real robotic deployment that are absent from purely simulated exercises: partial observability of the environment, 
a safety requirement to keep distance from obstacles, the need for smooth trajectories, and the possibility of replanning when 
new regions of the map become visible.

Students receive a GitHub Classroom repository\footref{repo} containing a single Python file, \texttt{astar.py}, along with five test maps in PGM format (\texttt{map1.pgm} through \texttt{map5.pgm}) and a \texttt{requirements.txt}. The test maps have $150 \times 73$ cells; with a resolution of $0.05 \mathrm{m/cell}$, each cell encodes three types of features: free space (pixel value 254), obstacles (pixel value 0), and unknown/unexplored regions (pixel value 205).

The file defines a single class, \texttt{AStarPathfinder}, with the following interface already implemented: the constructor, which receives the map array, start and goal coordinates, and two tunable parameters (\texttt{wall\_influence} and \texttt{buffer\_factor}); a \texttt{prep\_map()} utility function, which loads and normalizes the PGM file into a NumPy array; a \texttt{plot\_path()} method for visualization; and a \texttt{run()} method that orchestrates the full pipeline. The \texttt{run()} method is called by the instructor-maintained robot navigation system\footnote{\href{https://github.com/Insper/ai\_ros2\_task}{https://github.com/Insper/ai\_ros2\_task}\label{project}} and is responsible for invoking all student-implemented methods in sequence, then returning the simplified path to the robot controller. The navigation wrapper then converts the returned grid waypoints into world coordinates and sends them one at a time to Nav2 as \texttt{NavigateToPose} goals in the \texttt{map} frame.

Students first implement and test their solution locally on their own computers using the five provided PGM test maps. Only after their implementation successfully solves all test cases are they allowed to deploy and evaluate it on the physical robot in the maze environment. Although the laboratory is equipped with multiple robots, only one physical maze is available. Consequently, teams take turns testing their implementations on the robot. As part of the project deliverables, each team is required to record a video of the robot completing the task and submit the video together with their source code.


The activity was graded according to the following rubric, assessed during a live test session with the physical robot 
navigating a maze built as a physical corridor environment and represented in the same PGM/occupancy-grid format 
used by the planner: \textit{Grade A}: The robot navigates from start to goal on the physical robot, maintains safe 
clearance from walls, produces smooth motion, and successfully passes through narrow corridors, including those with 
additional obstacles; \textit{Grade B}: Same as A, but the robot fails to navigate through narrow passages; \textit{Grade C}: 
The robot reaches the goal on the physical robot, but passes too close to the walls and exhibits abrupt, jerky movement; 
\textit{Grade D}: The algorithm produces a coherent path in simulation only; the physical robot test was not 
successful, and \textit{Grade I}: The implementation does not produce a valid path even in simulation, or the student was absent in more than one of the three lab sessions.


This activity was first offered in 2023, when the use of AI coding assistants was not yet widespread among students. 
At that time, it was reasonable to assume that the submitted implementations reflected the students' own reasoning. Since then, 
the availability of large language models capable of generating functional Python code has made this assumption unreliable.
To address this, the course adopted a mandatory oral examination component. Between the submission deadline and one week afterward, 
any student could be called to explain their implementation in a one-on-one session with the instructor. Students who could not 
explain the code they submitted received a grade of I, regardless of how the robot performed during the live test. This measure 
was introduced not to prohibit the use of AI tools, but to ensure that students could demonstrate understanding of the algorithms 
they submitted, which remains the core learning objective of the activity.

\section{Evaluation}
\label{sec:evaluation}

The evaluation aimed to investigate how students perceived the proposed path-planning activity and whether the design choices 
adopted in the project effectively supported the intended learning objectives. To collect evidence, we administered an anonymous post-activity questionnaire to students who did the project during the 2026.1 offering of the course.  A total of 26 students completed the questionnaire, corresponding to 65\% of the enrolled class. All participants signed an informed consent form before taking part in the study. The questionnaire was administered online, and participants were given a one-week period to submit their responses after the completion of the activity.

The questionnaire was therefore designed to evaluate whether students perceived improvements in their understanding of search algorithms, recognized the practical constraints introduced by physical robots, and considered the abstraction of the robotics infrastructure beneficial to their learning.
The questionnaire combined Likert-scale items and an open-ended question. The Likert-scale items were rated on a five-point scale ranging from strongly disagree to strongly agree.

The questionnaire was organized into seven dimensions: learning outcomes, motivation, perceived benefits of abstraction, perceived costs of abstraction, workload, 
interest in extending the activity and use of Generative AI during the activity. The questions were: (Q1) The activity helped 
me better understand AI search algorithms; (Q2) The activity increased my interest in robotics and applied AI; (Q3) The project 
helped me recognize practical limitations of real-world robots; (Q4) Working with an incomplete map made path-planning 
challenges clearer; (Q5) Providing a project with only a single class (file) to complete allowed me to focus on the most important 
concepts of the activity; (Q6) Hiding ROS and robot-control details facilitated my learning; (Q7) I would have liked greater 
exposure to the internal components of the robotic system; (Q8) Providing a project with only a single file to complete made the 
activity feel artificial or disconnected from a real robotic system; (Q9) The difficulty level of the activity was appropriate 
for my level of knowledge; (Q10) The technical complexity of the activity was well balanced; (Q11) The activity required more 
software-integration effort than algorithmic reasoning; (Q12) I would be interested in implementing additional components of 
the robotic system (e.g., localization, mapping, or control); (Q13) Adding computer vision components would make the activity 
more interesting; (Q14) Adding more components to the project would likely reduce the focus on path-planning algorithms, and (Q15) 
I would have been able to complete the project without the use of AI/LLM tools.

Besides the Likert-scale items, an open-ended question was included to gather qualitative feedback, suggestions, and 
reflections that could not be captured through predefined response options. The open-ended question was: ``\textit{Do you have any additional comments, suggestions, or experiences 
you would like to share that could help improve this activity or the course in future semesters?}"

\subsection{Results}

Internal consistency was assessed using Cronbach's alpha for dimensions containing three items and inter-item correlations 
for dimensions containing two items. Statements Q1, Q3, and Q4 were grouped into the learning outcomes dimension. This set 
of items demonstrated high internal consistency (Cronbach's $\alpha$ = 0.82), providing evidence that they measure a common 
underlying construct related to students' perceived learning. Questions Q9 and Q10 were grouped into the workload dimension. 
The Spearman correlation coefficient between these items was 0.79, indicating a strong positive association and supporting their 
use as measures of the same underlying workload construct. Statements Q12 and Q13 were grouped into the interest in increased 
realism dimension. The Spearman correlation coefficient between these items was 0.60, indicating a moderate positive association 
and suggesting that they capture a common interest in extending the activity with additional robotic components and 
capabilities. Those allowed us to calculate the mean of the items in each dimension, resulting in three new variables: 
learning outcomes, interest in increased realism, and workload.

\begin{figure*}[htbp]
\centering
\includegraphics[width=1\textwidth]{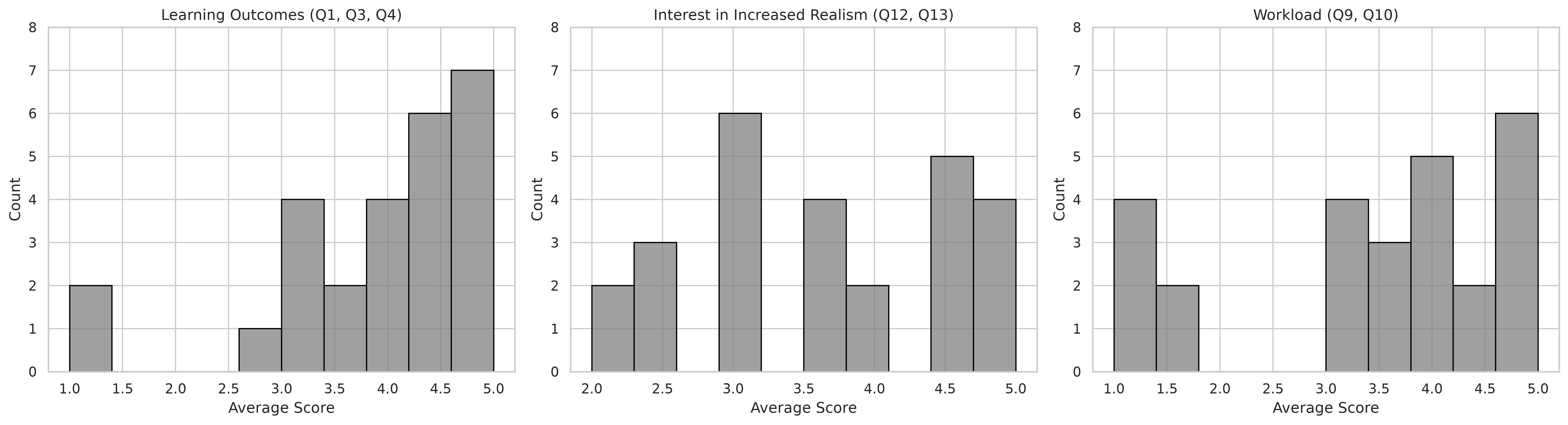}
\caption{Histograms of the values for each dimension: learning outcomes, interest in increased realism, and workload.}
\label{fig:histograms}
\end{figure*}

In the Figure \ref{fig:histograms} we present the histograms of the values for each dimension. The histograms show that the majority
of the students reported positive learning outcomes. The interest in increased realism dimension shows a more balanced distribution, 
indicating that while some students are interested in extending the activity, others may not be as motivated. 
The workload dimension shows that most students found the activity to be of appropriate difficulty, with a few reporting higher 
levels of perceived workload.

\begin{figure}[htbp]
\centering
\includegraphics[width=0.4\textwidth]{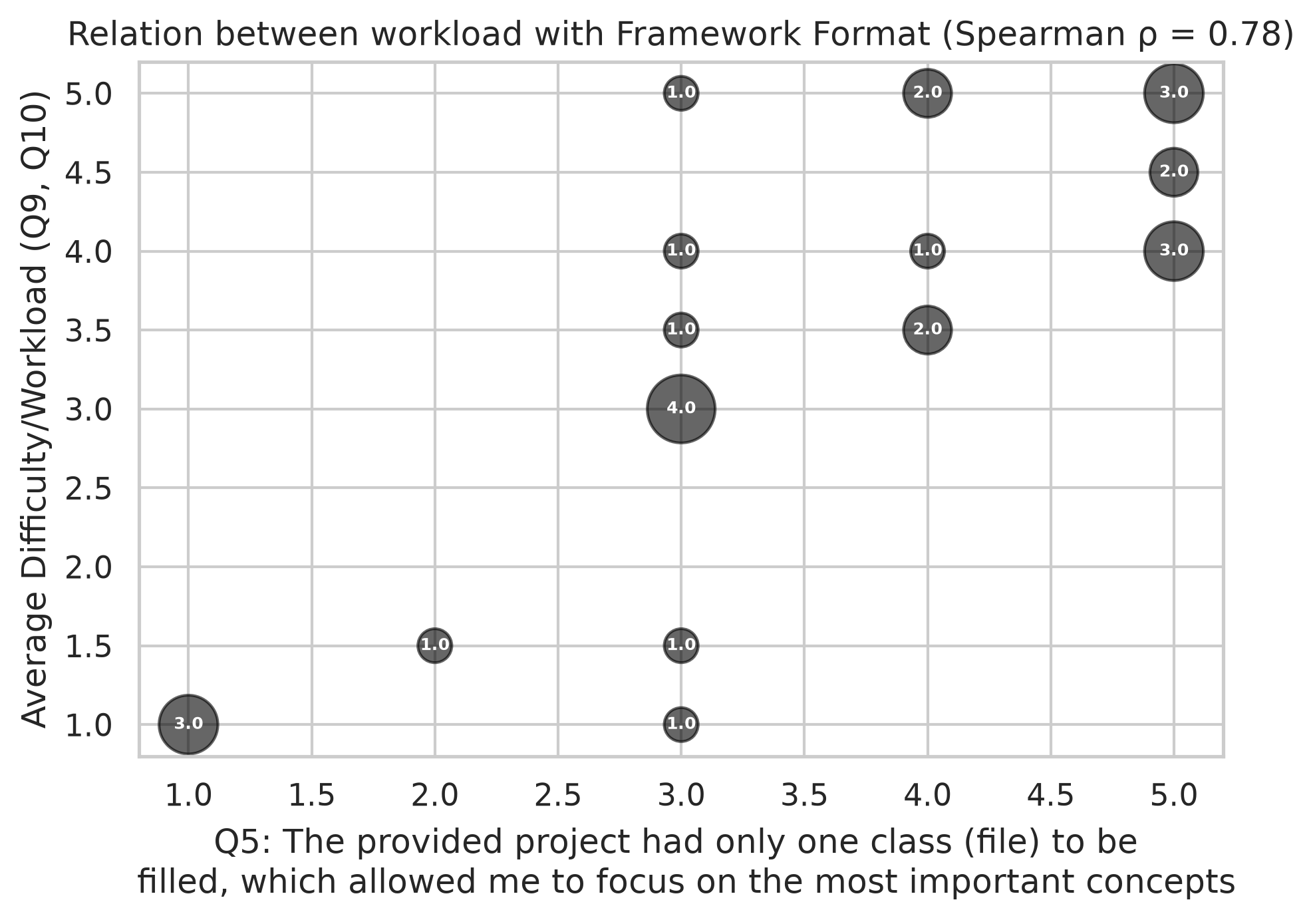}
\caption{Relation between Q5 and workload dimension}
\label{fig:scatter_q5}
\end{figure}

\begin{figure}[htbp]
\centering
\includegraphics[width=0.4\textwidth]{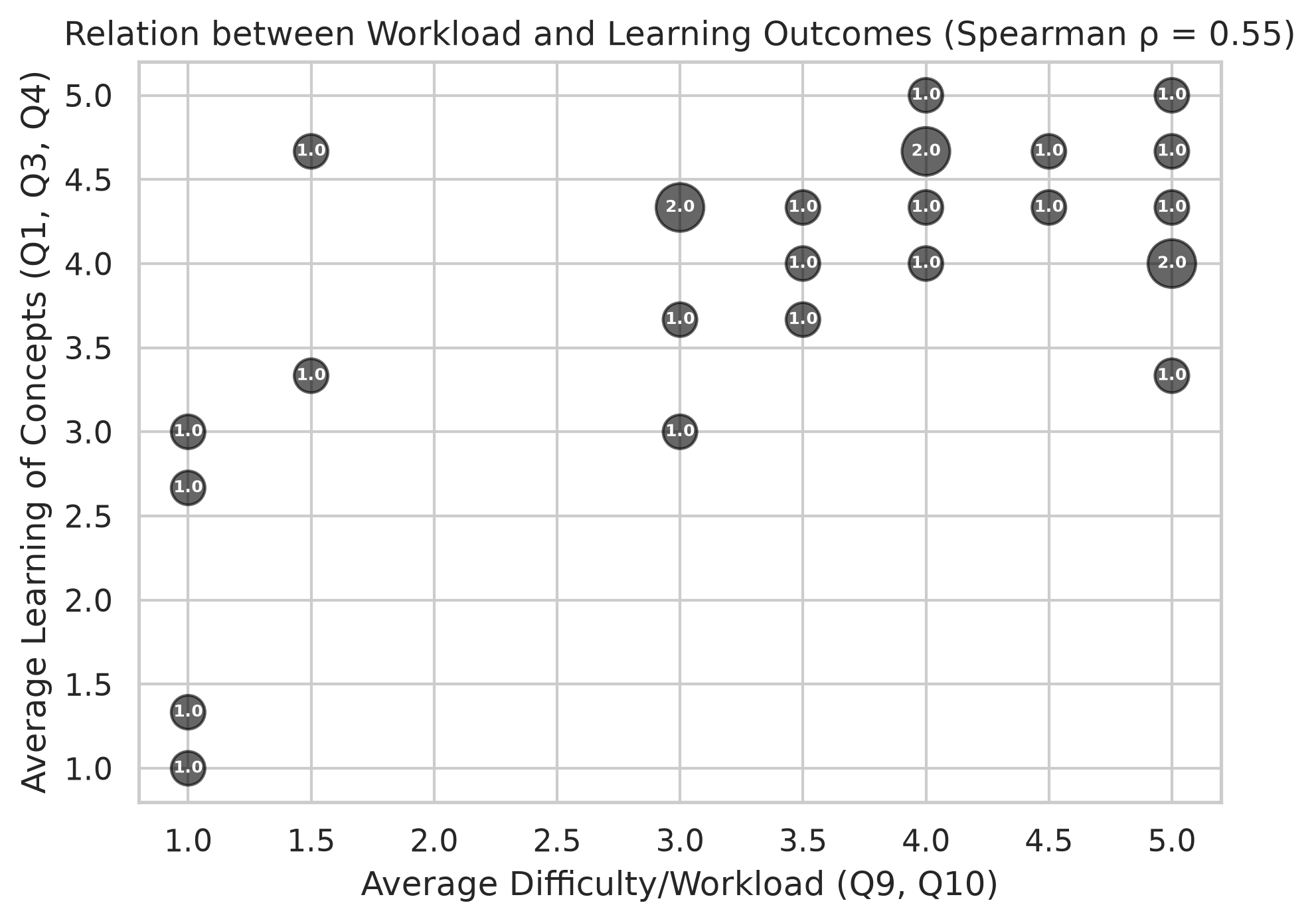}
\caption{Relation between learning outcomes and perceived calibration of difficulty}
\label{fig:scatter_learning_outcomes}
\end{figure}

The workload dimension has a strong positive correlation with item Q5 (Spearman $\rho = 0.78$), which is related to the 
perceived benefits of abstraction. This suggests that students who reported a manageable workload also recognized the benefits 
of abstraction in the activity (Figure \ref{fig:scatter_q5}). The same dimension also has a moderate positive correlation with the learning outcomes 
dimension (Spearman $\rho = 0.55$), indicating that students who reported a manageable workload also reported positive 
learning outcomes (Figure \ref{fig:scatter_learning_outcomes}).

The learning outcomes dimension has a moderate correlation with question Q5 (Spearman $ \rho = 0.57$), which 
is related to the perceived benefits of abstraction. This suggests that students who reported positive learning outcomes also 
recognized the benefits of abstraction in the activity.

\begin{figure*}[htbp]
\centering
\includegraphics[width=1\textwidth]{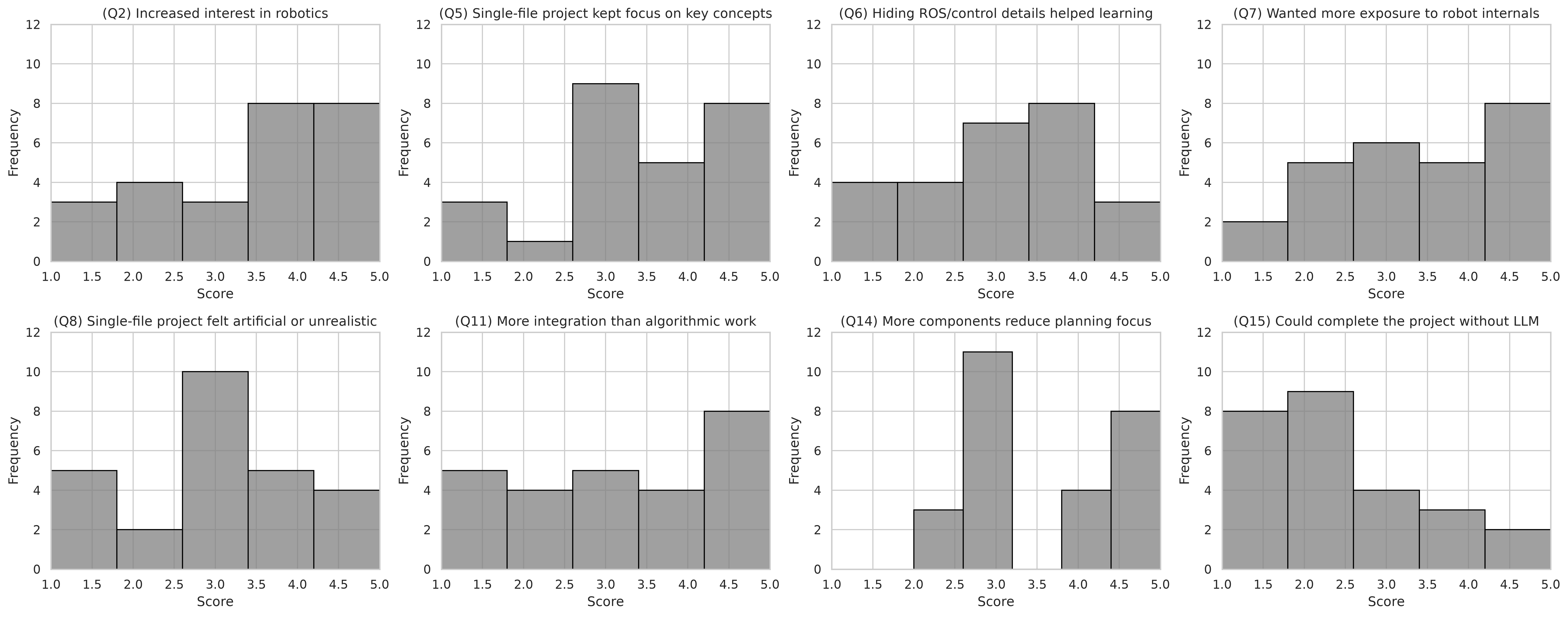}
\caption{Histograms of responses to selected survey questions (Q2, Q5–Q8, Q11, Q14–Q15)}
\label{fig:histograms2}
\end{figure*}

Figure \ref{fig:histograms2} presents the distribution of responses for each 
questionnaire item. Three results stand out. First, 16 students (62\%) selected agree or strongly agree for Q2 (The activity increased my interest 
in robotics and applied AI), suggesting that the activity had a positive impact on students' motivation and interest in the subject. Second, 17 
students (65\%) selected disagree or strongly disagree for Q15 (I would have 
been able to complete the project without the use of AI/LLM tools), 
indicating that a substantial portion of the class perceived AI-assisted 
tools as important for completing the activity.

A third notable result concerns Q14 (Adding more components to the project would likely 
reduce the focus on path-planning algorithms). Responses were divided into two similarly 
sized groups. Twelve students (46\%) agreed or strongly agreed that increasing the scope of 
the project would reduce its focus on search algorithms, whereas eleven students (42\%) 
selected the neutral option. This distribution suggests that, although many students 
recognized the pedagogical value of keeping the project narrowly focused, a substantial 
proportion were uncertain about the potential trade-off between increasing the realism of the activity and maintaining emphasis on the intended learning objectives.

Only seven participants responded to the open-ended question. Their comments clustered around three main topics: insufficient time for the project, difficulty understanding and implementing the complete solution without AI/LLM tools, and the activity’s proximity to the end of the semester, which further complicated time management. For example, one student noted that “the deadline was very short during a particularly critical week” and that the one-week duration made it difficult to dedicate sufficient time to the work rather than “simply do it to submit it.” Another participant stated that, given the limited time, “I honestly would not have been able to apply everything without the help of an LLM/AI,” while also characterizing the activity as “excellent” for broadening their understanding of how a search algorithm can solve a maze.

\section{Discussion and Conclusion}
\label{sec:discussion}

The results indicate that the proposed activity achieved its primary educational objectives. Most participants reported that the activity improved their understanding of AI search algorithms and increased their interest in robotics and applied AI. These findings are consistent with previous studies reporting that educational robotics can enhance student motivation and engagement when supported by an appropriate instructional design \cite{benittiExploringEducationalPotential2012c,anwarSystematicReviewStudies2019}. Together, these results suggest that exposing students to authentic robotic constraints, while abstracting away the underlying robotics infrastructure, can provide a meaningful bridge between theoretical AI concepts and their practical application.

Students who reported stronger learning outcomes also tended to perceive the abstraction of the ROS 2 infrastructure positively and considered the workload appropriate. This relationship supports the central design decision of the activity: reducing the cognitive load associated with robotics middleware appears to have allowed students to concentrate on the intended AI concepts. 
Although a few students reported stress associated with the activity, the qualitative responses indicate that this was primarily related to the limited project duration and its proximity to the end of the semester rather than to the technical scope itself. This differs from previous reports, where student stress was mainly attributed to the open-ended nature of robotics projects \cite{santosImpactEducationalRobots2023,jormanainenIntensiveRoboticsCourse2024}. 

The questionnaire also provides evidence regarding the appropriate scope of the activity. Responses to Q7, Q14, and the \textit{Interest in Increased Realism} dimension do not provide clear evidence that students wished to interact directly with ROS or substantially increase the technical scope of the project. Instead, responses suggest that many students either preferred the current level of abstraction or were uncertain about the educational benefits of exposing additional robotics components. This finding reinforces the rationale for maintaining the activity focused on AI algorithms within a general Artificial Intelligence course. Students interested in deeper exposure to robotics software infrastructure would likely benefit more from a dedicated robotics course, as also suggested in previous work on ROS-based curricula \cite{pintoROS2BasedRoboticsCourse2025,lima2023upgrading,juniorAttabot20OpenSource2023}.

One result deserves particular attention: most students reported that they would not have been able to complete the activity without the assistance of AI-based coding tools. 
This finding raises broader questions about the role of generative AI in programming-intensive educational activities. Rather than attempting to prohibit the use of such tools, future offerings should investigate how they can be incorporated into the instructional design while ensuring that students continue to develop a genuine understanding of the underlying algorithms.

This study is limited to a single cohort at a single institution. Of the 40 enrolled students, 26 (65\%) voluntarily completed the questionnaire; therefore, the responses may be affected by self-selection, potentially overrepresenting more engaged students. The study also did not include a control or comparison condition. Moreover, the empirical evidence reported here consists solely of students’ self-reported perceptions, and no direct learning outcome was measured. Accordingly, the findings should be interpreted as evidence of perceived benefits of the activity rather than of demonstrated improvements in students’ understanding of AI search algorithms.

This work contributes an educational activity that enables undergraduate AI students to experience realistic robotic path-planning problems without requiring prior knowledge of ROS or robotics middleware. More broadly, it demonstrates that carefully abstracting the robotics infrastructure can preserve authentic engineering challenges while maintaining the instructional focus on AI search algorithms. The evaluation suggests that this design promotes positive learning experiences and motivation while keeping the workload manageable. 
To facilitate adoption and replication, we also make the complete \textit{AI ROS 2 Path Planning Activity}\footref{project} publicly available as an open-source educational resource, including the instructor framework and student template. 

\bibliographystyle{IEEEtran}
\bibliography{references}

@inproceedings{10.1145/3626252.3630841,
author = {dos Santos Montagner, Igor and Corsi Ferr\~{a}o, Rafael and Kurauchi, Andrew and Silva, Mariana and Zilles, Craig},
title = {Evaluating Mastery-oriented Grading in an Intensive CS1 Course},
year = {2024},
isbn = {9798400704239},
publisher = {Association for Computing Machinery},
address = {New York, NY, USA},
url = {https://doi-org.proxy2.library.illinois.edu/10.1145/3626252.3630841},
doi = {10.1145/3626252.3630841},
booktitle = {Proceedings of the 55th ACM Technical Symposium on Computer Science Education V. 1},
pages = {303–309},
numpages = {7},
location = {Portland, OR, USA},
series = {SIGCSE 2024}
}

@article{agnihotriTeachingAutonomousSystems2020,
  title = {Teaching {{Autonomous Systems}} at 1/10th-Scale: {{Design}} of the {{F1}}/10 {{Racecar}}, {{Simulators}} and {{Curriculum}}},
  author = {Agnihotri, Abhijeet and O'Kelly, Matthew and Mangharam, Rahul and Abbas, Houssam},
  year = 2020,
  langid = {english}
}

@article{anwarSystematicReviewStudies2019,
  title = {A {{Systematic Review}} of {{Studies}} on {{Educational Robotics}}},
  author = {Anwar, Saira and Bascou, Nicholas Alexander and Menekse, Muhsin and Kardgar, Asefeh},
  year = 2019,
  month = jul,
  journal = {Journal of Pre-College Engineering Education Research (J-PEER)},
  volume = {9},
  number = {2},
  issn = {2157-9288},
  doi = {10.7771/2157-9288.1223},
  urldate = {2026-06-23},
  langid = {english}
}

@article{benittiExploringEducationalPotential2012c,
  title = {Exploring the Educational Potential of Robotics in Schools: {{A}} Systematic Review},
  shorttitle = {Exploring the Educational Potential of Robotics in Schools},
  author = {Benitti, Fabiane Barreto Vavassori},
  year = 2012,
  month = apr,
  journal = {Computers \& Education},
  volume = {58},
  number = {3},
  pages = {978--988},
  issn = {03601315},
  doi = {10.1016/j.compedu.2011.10.006},
  urldate = {2026-06-23},
  copyright = {https://www.elsevier.com/tdm/userlicense/1.0/},
  langid = {english}
}

@inproceedings{ikedaGuidingDevelopmentUndergraduate2023,
  title = {Guiding the {{Development}} of {{Undergraduate Educational Robotics}}},
  booktitle = {Proceedings of the {{ACM Conference}} on {{Global Computing Education Vol}} 1},
  author = {Ikeda, Bryce and Hoelscher, Janine and Alterovitz, Ron and Szafir, Daniel},
  year = 2023,
  month = dec,
  pages = {71--77},
  publisher = {ACM},
  address = {Hyderabad India},
  doi = {10.1145/3576882.3617928},
  urldate = {2026-06-23},
  isbn = {979-8-4007-0048-4},
  langid = {english}
}

@inproceedings{jormanainenIntensiveRoboticsCourse2024,
  title = {Intensive {{Robotics Course Projects Improve Higher Education Students}}' {{Intrinsic Motivation}} and {{Learning Outcomes}}},
  booktitle = {Robotics in {{Education}}},
  author = {Jormanainen, Ilkka and Yigzaw, Samuel and Tukiainen, Markku},
  editor = {Balogh, Richard and Obdr{\v z}{\'a}lek, David and Fislake, Martin},
  year = 2024,
  pages = {29--41},
  publisher = {Springer Nature Switzerland},
  address = {Cham},
  doi = {10.1007/978-3-031-67059-6_4},
  isbn = {978-3-031-67059-6},
  langid = {english}
}

@incollection{jormanainenSimulationVsReality2025,
  title = {Simulation vs. {{Reality}}: {{Does It Matter}}? {{Investigating Student Motivation}} in {{Robotics Course Projects}} in {{Hybrid Learning Setting}}},
  shorttitle = {Simulation vs. {{Reality}}},
  booktitle = {Robotics in {{Education}}},
  author = {Jormanainen, Ilkka and Yigzaw, Samuel and {Uwu-khaeb}, Lannie and Tukiainen, Markku},
  editor = {Balogh, Richard and Obdr{\v z}{\'a}lek, David and Fachantidis, Nikolaos},
  year = 2025,
  volume = {1544},
  pages = {418--430},
  publisher = {Springer Nature Switzerland},
  address = {Cham},
  doi = {10.1007/978-3-031-98762-5_35},
  urldate = {2026-06-23},
  isbn = {978-3-031-98761-8 978-3-031-98762-5},
  langid = {english}
}

@inproceedings{juniorAttabot20OpenSource2023,
  title = {Attabot 2.0: {{An Open-Source Educational Robot}} for {{Mechatronics}} and {{Robotics Studies}}},
  shorttitle = {Attabot 2.0},
  booktitle = {2023 {{Latin American Robotics Symposium}} ({{LARS}}), 2023 {{Brazilian Symposium}} on {{Robotics}} ({{SBR}}), and 2023 {{Workshop}} on {{Robotics}} in {{Education}} ({{WRE}})},
  author = {J{\'u}nior, Jos{\'e} Divino Ferreira and Da Silva Fonseca, Jo{\~a}o Paulo and De Souza Tavares, Jos{\'e} Jean Paul Zanlucchi},
  year = 2023,
  month = oct,
  pages = {603--608},
  issn = {2643-685X},
  doi = {10.1109/LARS/SBR/WRE59448.2023.10333016},
  urldate = {2026-06-23}
}

@inproceedings{koenigDesignUseParadigms2004,
  title = {Design and Use Paradigms for {{Gazebo}}, an Open-Source Multi-Robot Simulator},
  booktitle = {2004 {{IEEE}}/{{RSJ International Conference}} on {{Intelligent Robots}} and {{Systems}} ({{IROS}})},
  author = {Koenig, N. and Howard, A.},
  year = 2004,
  month = sep,
  volume = {3},
  pages = {2149-2154 vol.3},
  doi = {10.1109/IROS.2004.1389727},
  urldate = {2026-06-23}
}

@inproceedings{lima2023upgrading,
  title = {Upgrading a {{TurtleBot3}} Robotics Platform to Support a Project-Based Computational Robotics Course},
  booktitle = {{{PAEE}}/{{ALE}}'2023, International Conference on Active Learning in Engineering Education},
  author = {Lima, L. S. C. and Montagner, I. S. and Viana Junior, A. A. and Miranda, F. R. and Cuenca, R. B.},
  year = 2023,
  volume = {13},
  pages = {285--293}
}

@inproceedings{pintoROS2BasedRoboticsCourse2025,
  title = {A {{ROS2-Based Robotics Course}} for {{Undergraduate Program}}},
  booktitle = {2025 {{Brazilian Symposium}} on {{Robotics}} ({{SBR}}) and 2025 {{Workshop}} on {{Robotics}} in {{Education}} ({{WRE}})},
  author = {Pinto, Milena F. and Carvalho, Lucas L.M. and Sousa, Lucas C. and Amorim, Johann S.J.C.C and Nascimento, Yuri S. and Castro, Gabriel G. R.},
  year = 2025,
  month = oct,
  pages = {308--313},
  issn = {2643-685X},
  doi = {10.1109/SBR/WRE66973.2025.11249644},
  urldate = {2026-06-23}
}

@inproceedings{santosImpactEducationalRobots2023,
  title = {The {{Impact}} of {{Educational Robots}} as {{Learning Tools}} in {{Specific Technical Classes}} in {{Undergraduate Education}}},
  booktitle = {2023 {{Latin American Robotics Symposium}} ({{LARS}}), 2023 {{Brazilian Symposium}} on {{Robotics}} ({{SBR}}), and 2023 {{Workshop}} on {{Robotics}} in {{Education}} ({{WRE}})},
  author = {Santos, Tatiana M.B. and Amorim, Johann S.J.C.C. and Carneiro, Mirella M. de O. and Campos, Victor F. and Manh{\~a}es, Aline G. and Lima, Jos{\'e} and Pinto, Milena F.},
  year = 2023,
  month = oct,
  pages = {631--636},
  issn = {2643-685X},
  doi = {10.1109/LARS/SBR/WRE59448.2023.10332959},
  urldate = {2026-06-23}
}

@book{russell2020artificial,
  title = {Artificial Intelligence: A Modern Approach},
  author = {Russell, Stuart J. and Norvig, Peter},
  year = {2020},
  edition = {4th},
  publisher = {Pearson},
  isbn = {9781292401133},
  url = {http://aima.cs.berkeley.edu/}
}

@article{macenski2022robot,
  title={Robot Operating System 2: Design, architecture, and uses in the wild},
  author={Macenski, Steven and Foote, Tully and Gerkey, Brian and Lalancette, Chris and Woodall, William},
  journal={Science Robotics},
  volume={7},
  number={66},
  pages={eabm6074},
  year={2022},
  publisher={American Association for the Advancement of Science}
}

@article{gymnasium,
  title={Gymnasium: A Standard Interface for Reinforcement Learning Environments},
  author={Farama Foundation and others},
  journal={arXiv preprint arXiv:2407.17032},
  year={2024}
}

\end{document}